\documentclass[conference]{IEEEtran}
\IEEEoverridecommandlockouts
\usepackage{times}
\usepackage{graphicx}
\usepackage{booktabs}
\usepackage{amsmath}
\usepackage{amsfonts}
\usepackage[numbers]{natbib}
\usepackage{multicol}
\usepackage[bookmarks=true]{hyperref}

\usepackage[table]{xcolor}
\definecolor{uniiobg}{RGB}{246,239,228} 

\makeatletter
\newcommand{\authornote}[1]{%
    \begingroup
    \renewcommand{\thefootnote}{}%
    \renewcommand{\@makefnmark}{}%
    \long\def\@makefntext##1{\noindent##1}%
    \footnotetext[0]{#1}%
    \endgroup
}
\makeatother

\begin{document}

\title{UniIO: Unified Cross-Platform Inertial Odometry via Self-Supervised Motion Representation Learning}

\author{Yuexin Mu$^1$, Jialong Liu$^1$, Zhaoyi Wang$^1$, Yufei Zhang$^1$, Changhao Chen$^{1\dagger}$}





\maketitle

\authornote{%
$^{1}$PEAK-Lab, The Hong Kong University of Science and Technology
(Guangzhou), Guangzhou, 511453, China. 

$^{\dagger}$Corresponding author email: changhaochen@hkust-gz.edu.cn
}

\begin{abstract}
Learning-based inertial odometry (IO) leverages IMU motion priors but relies on costly motion labels or external sensor supervision. Variations in motion dynamics and sensor characteristics hinder cross-platform generalization, often requiring platform-specific models. We propose UniIO, a unified cross-platform IO framework that learns transferable motion representations through self-supervised masked reconstruction of unlabeled IMU sequences. The pretrained encoder is fine-tuned with a shared probabilistic velocity regression head to estimate body-frame velocities and their associated uncertainties across platforms, without platform-specific heads or expert networks. Furthermore, we introduce a covariance-intersection-based historical filtering mechanism to fuse predictions from overlapping IMU windows while accounting for unknown correlations between prediction errors. Extensive experiments on five public datasets demonstrate state-of-the-art performance using a single unified model, reducing average velocity error (AVE) and absolute trajectory error (ATE) by 41.5\% and 31.4\%, respectively, compared with the strongest dataset-specific baselines.
\end{abstract}


\section{Introduction}
Inertial odometry (IO) estimates ego-motion from an IMU's acceleration and angular velocity measurements~\cite{chen2024survey}. Unlike vision- and LiDAR-based odometry~\cite{qin2018vins,xu2022fast}, IO does not rely on environmental features, enabling continuous, high-frequency motion estimation under challenging conditions such as poor illumination, limited texture, and geometric degeneracy~\cite{zhao2025tartanimu,qiu2025airio}. Its compact size, low power consumption, and low cost also make MEMS-based IO attractive for motion tracking, autonomous navigation, and state estimation~\cite{chen2024survey,zhao2025tartanimu}.

Despite these advantages, low-cost MEMS IMUs are susceptible to biases, thermal drift, and random noise, whose integration leads to accumulating trajectory errors~\cite{chen2018ionet,chen2024survey}. Learning-based IO addresses this problem by exploiting motion priors learned from IMU data, either through direct motion prediction or learned constraints for inertial state estimation~\cite{chen2018ionet,liu2020tlio,zeinali2024imunet}. However, existing methods typically rely on ground-truth motion labels~\cite{liu2020tlio,herath2020ronin,qiu2025airio} or supervisory signals from visual or LiDAR sensors~\cite{han2019deepvio,choi2026kissimu}. Furthermore, variations in motion dynamics, sensor configurations, and noise characteristics across platforms hinder cross-platform generalization. Existing cross-platform approaches address this heterogeneity using platform-specific components, such as the velocity regression heads in TartanIMU~\cite{zhao2025tartanimu} and expert networks in X-IONet~\cite{shen2026xionet}.

These limitations present two key challenges to the practical deployment of learning-based IO. First, acquiring accurate ground-truth motion labels is expensive, leaving large amounts of real-world IMU data underutilized. Methods that depend on external supervision cannot fully exploit these abundant unlabeled measurements to learn generalizable inertial representations. Second, the substantial differences in motion dynamics and sensor characteristics across platforms hinder the transfer of learned models. Reliance on platform-specific components further limits the scalability of existing approaches and complicates deployment across heterogeneous systems.

\begin{figure}[t]
    \centering
    \includegraphics[width=1.0\columnwidth]{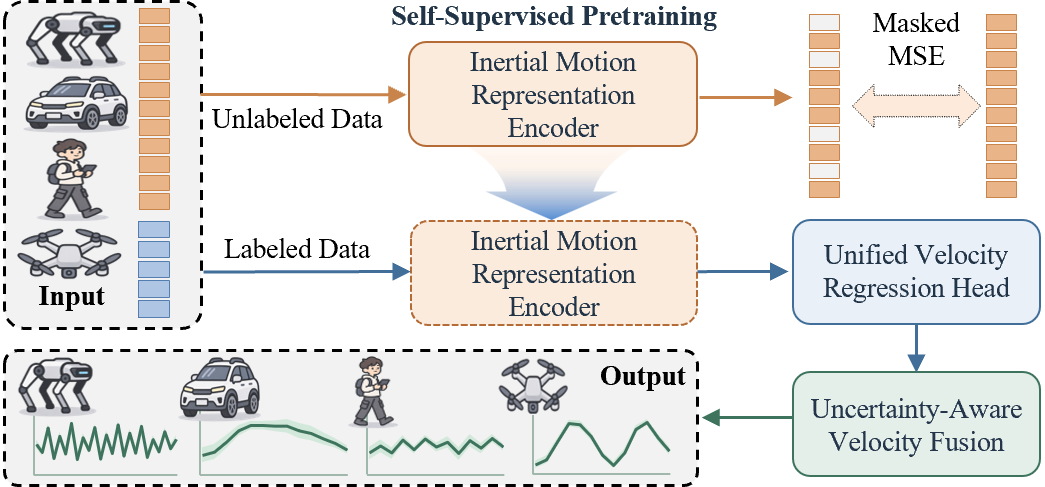}
    \vspace{-15pt}
    \caption{Conceptual overview of UniIO. Self-supervised masked reconstruction learns transferable representations from unlabeled IMU data, followed by supervised fine-tuning with a unified velocity head for cross-platform motion estimation. Uncertainty-aware historical fusion further refines velocity predictions from overlapping windows.}
    \label{fig:method_concept}
    \vspace{-15pt}
\end{figure}

To address these challenges, we propose \textbf{UniIO}, a \textbf{Uni}fied cross-platform \textbf{I}nertial \textbf{O}dometry framework that self-supervised learns transferable motion representations from unlabeled IMU data and estimates motion using a shared velocity regression head, as illustrated in Fig.~\ref{fig:method_concept}. Unlike previous cross-platform approaches that rely on platform-specific regression heads or expert networks \cite{zhao2025tartanimu,shen2026xionet}, UniIO employs a single prediction model across heterogeneous platforms without platform-specific components. Specifically, we first pretrain a Transformer-based motion encoder on unlabeled IMU sequences from diverse platforms through multi-scale masked reconstruction. We then jointly fine-tune the pretrained encoder and a unified velocity regression head on labeled data pooled across platforms, enabling simultaneous prediction of interval-wise body-frame velocities and their associated uncertainties. Finally, we introduce a covariance-intersection-based uncertainty-aware filtering mechanism that recursively fuses estimates of the same motion interval from overlapping IMU windows, exploiting complementary temporal information while accounting for unknown correlations between prediction errors.

We evaluate UniIO on five public datasets, including TLIO~\cite{liu2020tlio}, MIPO~\cite{yang2023multi}, GrandTour~\cite{tuna2026grandtour}, Humanoid~\cite{qiu2026ssio}, and TartanIMU~\cite{zhao2025tartanimu}. Results demonstrate that UniIO achieves state-of-the-art inertial odometry performance across diverse motion platforms using a single unified model. 
Compared with the best-performing baselines on each dataset, UniIO reduces AVE and ATE by averages of 41.5\% and 31.4\%, respectively. 
The main contributions are summarized as follows:

\begin{itemize}
    \item We propose UniIO, a unified cross-platform inertial odometry framework that learns transferable motion representations through self-supervised masked reconstruction of unlabeled IMU sequences and enables velocity estimation across heterogeneous platforms using a single shared regression head.

    \item We develop a covariance-intersection-based historical filtering mechanism that recursively fuses velocity predictions from overlapping IMU windows, exploiting complementary temporal observations while accounting for unknown prediction-error correlations.

    \item We conduct extensive evaluations on five public datasets covering diverse motion platforms. UniIO achieves state-of-the-art performance using a single unified model, reducing AVE and ATE by averages of 41.5\% and 31.4\%, respectively, compared with the strongest dataset-specific baselines.

\end{itemize}

\section{Related Work}

Conventional IO integrates IMU measurements, leading to error accumulation due to sensor biases and noise~\cite{chen2024survey}.
Learning-based IO mitigates this limitation by learning motion priors from inertial sequences.
IONet~\cite{chen2018ionet} and RoNIN~\cite{herath2020ronin} exploit neural networks for inertial motion estimation, while TLIO~\cite{liu2020tlio} incorporates learned displacement predictions and uncertainties into an extended Kalman filter.
IMUNet~\cite{zeinali2024imunet} improves computational efficiency through lightweight architectures, and AirIO~\cite{qiu2025airio} improves motion estimation for highly dynamic UAVs through body-frame representations and attitude information.
Despite their effectiveness, these methods rely on labeled motion data to learn motion priors, limiting their ability to exploit abundant unlabeled inertial measurements.

Self-supervised learning reduces reliance on ground-truth motion labels by deriving supervisory signals from sensor observations or physical priors.
DeepVIO~\cite{han2019deepvio} exploits visual geometric constraints, while KISS-IMU~\cite{choi2026kissimu} generates supervisory signals through LiDAR registration and pose graph optimization.
However, these approaches require additional sensing modalities or task-specific physical models.
More recently, SSIO~\cite{qiu2026ssio} derives supervision directly from IMU integration but trains separate models for individual datasets.
LIMU-BERT~\cite{xu2021limu} investigates self-supervised IMU representation learning for mobile sensing tasks, such as human activity recognition. 

Learning-based IO has expanded from pedestrian navigation to ground vehicles~\cite{brossard2019rins,brossard2020ai,tang2022odonet}, legged robots~\cite{buchanan2022learning,buchanan2022deep}, and drones~\cite{cioffi2023learned}.
However, differences in motion dynamics, sensor mounting, and noise characteristics limit cross-platform generalization.
To improve generalization, EqNIO~\cite{jayanth2025eqnio} incorporates physical symmetries into the network architecture through canonical displacement priors.
Tartan IMU~\cite{zhao2025tartanimu} adopts a shared feature extraction backbone with platform-specific velocity regression heads, while X-IONet~\cite{shen2026xionet} employs platform-specific expert networks.
Although these methods extend IO to heterogeneous platforms, their reliance on platform-specific prediction modules limits the development of a unified cross-platform model.

\begin{figure*}[t]
    \centering
    \includegraphics[width=0.9\textwidth]{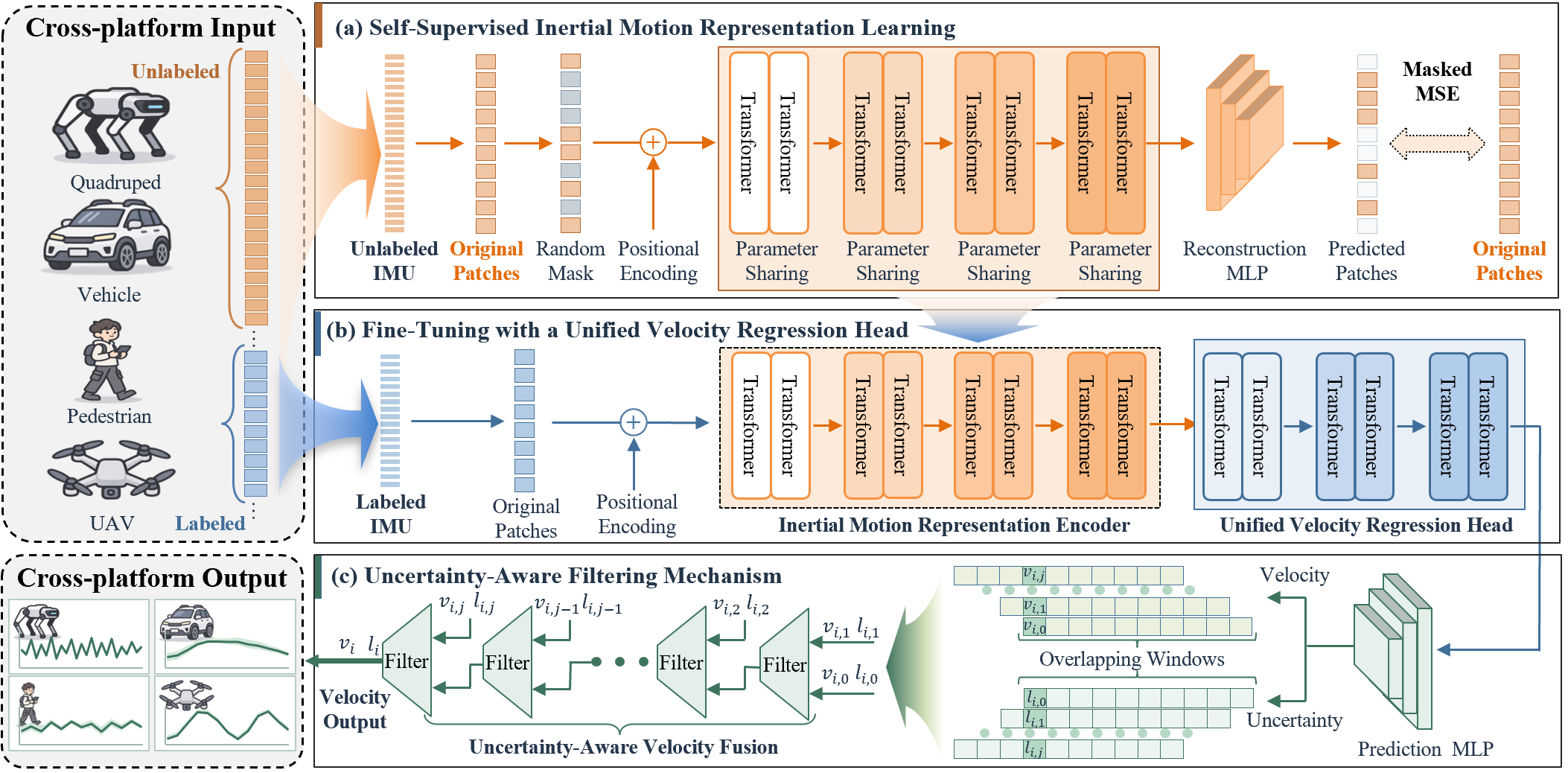}

    \vspace{-10pt}
    \caption{Framework overview of UniIO. (a) Self-supervised pretraining learns transferable motion representations through masked IMU reconstruction. (b) Joint fine-tuning enables cross-platform velocity and uncertainty estimation with a unified regression head. (c) Uncertainty-aware filtering fuses predictions from overlapping IMU windows through covariance intersection.}
    \label{fig:system_overview}

    \vspace{-15pt}
\end{figure*}

\section{Method}

As illustrated in Fig.~\ref{fig:system_overview}, UniIO comprises a self-supervised motion encoder, a unified velocity regression head, and an uncertainty-aware historical filtering module.
The motion encoder is pretrained through multi-scale masked reconstruction to learn transferable representations from unlabeled IMU data.
The pretrained encoder is then jointly fine-tuned with a unified velocity regression head to estimate body-frame velocities and their associated uncertainties.
Finally, velocity predictions for the same motion interval from overlapping windows are fused according to their uncertainties, further improving estimation accuracy.

Consider an IMU sampling at $h$ Hz, with each measurement consisting of specific force $\mathbf a\in\mathbb R^3$ and angular velocity $\boldsymbol\omega\in\mathbb R^3$.
The measurements collected during the $i$-th second are represented as: 
\begin{equation}
    \mathbf X_i
    =
    \begin{bmatrix}
        \mathbf a_{i,0}^{\top}
        & \boldsymbol\omega_{i,0}^{\top}\\
        \vdots & \vdots\\
        \mathbf a_{i,h-1}^{\top}
        & \boldsymbol\omega_{i,h-1}^{\top}
    \end{bmatrix}.
    \label{eq:imu_sequence}
\end{equation}
A $k$-second sliding window ending at interval $j$ ($j\geq k-1$) is represented as
$\mathbf W_j=\operatorname{vstack}(\mathbf X_{j-k+1},\ldots,\mathbf X_j)$, containing $T=hk$ IMU measurements.
Let $\mathcal I_j=\{j-k+1,\ldots,j\}$ denote the motion intervals covered by window $\mathbf W_j$.

We formulate inertial motion estimation as:
\begin{equation}
    \begin{aligned}
        (\hat{\mathbf v}_{i,j}^{b},
        \hat{\boldsymbol\Sigma}_{i,j})
        &=
        [\mathcal F_2(\mathcal F_1(\mathbf W_j))]_i,\\
        (\tilde{\mathbf v}_i^{b},
        \tilde{\boldsymbol\Sigma}_i)
        &=
        \mathcal F_3
        \left(
            (\hat{\mathbf v}_{i,j}^{b},
            \hat{\boldsymbol\Sigma}_{i,j})_{j\in\mathcal J_i}
        \right),
    \end{aligned}
    \label{eq:unified_motion_model}
\end{equation}
where $\mathcal F_1$, $\mathcal F_2$, and $\mathcal F_3$ denote the motion encoder, unified velocity regression head, and historical filtering module, respectively.
For each interval $i\in\mathcal I_j$, the network predicts the mean body-frame velocity $\hat{\mathbf v}_{i,j}^{b}$ and associated covariance $\hat{\boldsymbol\Sigma}_{i,j}$.
$\mathcal J_i$ denotes the chronologically ordered indices of windows covering interval $i$, whose predictions are recursively fused to obtain $\tilde{\mathbf v}_i^{b}$ and $\tilde{\boldsymbol\Sigma}_i$.

\subsection{Self-Supervised Transferable Motion Representation}
\label{sec:pretraining}

To reduce reliance on motion annotations and facilitate cross-platform generalization, we adopt self-supervised learning to extract transferable motion representations from unlabeled IMU data across heterogeneous platforms.
As illustrated in Stage~(a) of Fig.~\ref{fig:system_overview}, the pretraining framework comprises a Transformer-based motion encoder and an MLP reconstruction head.

Given an IMU window $\mathbf W_j$, we group every $p$ consecutive measurements into a patch, yielding $N=T/p$ non-overlapping patches $\{\mathbf p_t\}_{t=1}^{N}$. To capture inertial dependencies at different temporal scales, we combine random-token masking and contiguous-span masking, encouraging the encoder to learn both local correlations and long-range motion patterns.
Let $\mathcal M_r$ and $\mathcal M_s$ denote the corresponding masked index sets, with $\mathcal M=\mathcal M_r\cup\mathcal M_s$ and $0<|\mathcal M|<N$.
Masked tokens are replaced with a learnable mask embedding, and positional embeddings are added to all tokens to preserve temporal order.

The Transformer encoder extracts contextual motion representations from masked tokens, employing pairwise parameter sharing between consecutive layers to improve parameter efficiency.
The resulting representations are then fed into an MLP reconstruction head to recover the original patches.
Both modules are jointly optimized by minimizing the mean squared reconstruction error over masked patches:
\begin{equation}
    L_{\mathrm{mask}}
    =
    \frac{
        \sum_{t\in\mathcal M}
        \|\hat{\mathbf p}_t-\mathbf p_t\|_2^2
    }{
        \sum_{t\in\mathcal M}
        \operatorname{dim}(\mathbf p_t)
    },
    \label{eq:masked_reconstruction}
\end{equation}
where $\mathbf p_t$ and $\hat{\mathbf p}_t$ denote the original and reconstructed patches at temporal index $t$.

After self-supervised pretraining across heterogeneous platforms, the reconstruction head is discarded, and the pretrained encoder $\mathcal F_1$ is retained to extract motion representations from unmasked IMU sequences for subsequent velocity regression.

\begin{table*}[htb!]
    \centering
    \caption{Comparison of velocity and trajectory estimation accuracy
    across different datasets and motion platforms.}
    \label{tab:accuracy_comparison}

    \vspace{-8pt}

    \setlength{\tabcolsep}{4pt}
    \renewcommand{\arraystretch}{1.15}

    \resizebox{\textwidth}{!}{%
    \begin{tabular}{@{}lcccccccccccccccccc@{}}
        \toprule

        \textbf{Method}
        & \multicolumn{2}{c}{\textbf{MIPO}}
        & \multicolumn{2}{c}{\textbf{GrandTour}}
        & \multicolumn{2}{c}{\textbf{TLIO}}
        & \multicolumn{2}{c}{\textbf{Humanoid}}
        & \multicolumn{2}{c}{\textbf{TartanIMU}}
        & \multicolumn{2}{c}{\textbf{TartanIMU(Car)}}
        & \multicolumn{2}{c}{\textbf{TartanIMU(Dog)}}
        & \multicolumn{2}{c}{\textbf{TartanIMU(Drone)}}
        & \multicolumn{2}{c}{\textbf{TartanIMU(Human)}} \\

        \cmidrule(lr){2-3}
        \cmidrule(lr){4-5}
        \cmidrule(lr){6-7}
        \cmidrule(lr){8-9}
        \cmidrule(lr){10-11}
        \cmidrule(lr){12-13}
        \cmidrule(lr){14-15}
        \cmidrule(lr){16-17}
        \cmidrule(lr){18-19}

        & AVE$\downarrow$ & ATE$\downarrow$
        & AVE$\downarrow$ & ATE$\downarrow$
        & AVE$\downarrow$ & ATE$\downarrow$
        & AVE$\downarrow$ & ATE$\downarrow$
        & AVE$\downarrow$ & ATE$\downarrow$
        & AVE$\downarrow$ & ATE$\downarrow$
        & AVE$\downarrow$ & ATE$\downarrow$
        & AVE$\downarrow$ & ATE$\downarrow$
        & AVE$\downarrow$ & ATE$\downarrow$ \\

        \midrule

        AI-IMU
        & 0.573 & 1.459
        & 0.641 & 5.820
        & 0.785 & 9.515
        & 1.935 & 19.972
        & 2.278 & 16.155
        & 0.649 & 11.174
        & 0.970 & 7.911
        & 7.049 & 32.329
        & 0.445 & 13.206 \\

        RoNIN
        & 0.157 & 0.429
        & 0.102 & 3.894
        & 0.160 & 2.420
        & 0.163 & 1.989
        & 0.428 & 7.266
        & 0.337 & 14.455
        & 0.214 & 5.122
        & 1.000 & 4.261
        & 0.159 & 5.227 \\

        AirIO
        & 0.120 & 0.310
        & 0.068 & 3.190
        & 0.081 & 1.890
        & 0.087 & 1.260
        & 0.720 & 10.808
        & 0.560 & 19.482
        & 0.502 & 9.821
        & 1.557 & 3.481
        & 0.260 & 10.448 \\

        TLIO
        & 0.160 & 0.487
        & 0.160 & 4.327
        & 0.161 & 2.872
        & 0.163 & 1.737
        & 0.435 & 9.154
        & 0.355 & 16.782
        & 0.198 & 11.844
        & 1.048 & 3.910
        & 0.137 & 4.080 \\

        TartanIMU$^*$
        & 0.135 & 0.496
        & 0.088 & 2.268
        & 0.177 & 3.017
        & 0.246 & 4.025
        & 0.350 & 4.406
        & 0.199 & 7.914
        & 0.129 & 2.479
        & 0.966 & 3.645
        & 0.107 & 3.585 \\

        XIONet$^*$
        & 0.144 & 0.491
        & 0.115 & 3.001
        & 0.261 & 3.372
        & 0.292 & 6.191
        & 0.485 & 6.365
        & 0.310 & 10.408
        & 0.161 & 5.040
        & 1.200 & 3.895
        & 0.268 & 6.119 \\

        \midrule

        \rowcolor{uniiobg}
        \textbf{UniIO}
        & \textbf{0.047} & \textbf{0.246}
        & \textbf{0.057} & \textbf{1.494}
        & \textbf{0.059} & \textbf{1.239}
        & \textbf{0.050} & \textbf{0.957}
        & \textbf{0.137} & \textbf{2.476}
        & \textbf{0.097} & \textbf{3.710}
        & \textbf{0.083} & \textbf{2.143}
        & \textbf{0.297} & \textbf{1.672}
        & \textbf{0.069} & \textbf{2.379} \\

        \rowcolor{uniiobg}
        \textit{Improvement}$^\dagger$
        & 60.8\% & 20.6\%
        & 16.2\% & 34.1\%
        & 27.2\% & 34.4\%
        & 42.5\% & 24.0\%
        & 60.9\% & 43.8\%
        & 51.3\% & 53.1\%
        & 35.7\% & 13.6\%
        & 69.3\% & 52.0\%
        & 35.5\% & 33.6\% \\

        \bottomrule
    \end{tabular}%
    }

    \vspace{2pt}
    \begin{minipage}{\textwidth}
        \footnotesize
        \textit{Notes.}
        $^*$ TartanIMU and X-IONet are cross-platform methods with
        platform-specific heads and expert networks, respectively.
        Other baselines are trained separately for each platform,
        whereas UniIO uses a single model across all platforms.

        $^\dagger$ Improvement denotes the relative error reduction
        achieved by UniIO compared with the best-performing baseline
        for each metric on each dataset.
    \end{minipage}

    \vspace{-12pt}
\end{table*}

\subsection{Fine-Tuning with a Unified Velocity Regression Head}
\label{sec:finetuning}

Existing cross-platform IO methods rely on platform-specific regression heads or expert networks~\cite{zhao2025tartanimu,shen2026xionet}.
To enable motion estimation without explicit platform identification, we introduce a unified velocity regression head built upon the pretrained motion encoder, comprising a Transformer decoder and two independent MLP branches for velocity and uncertainty estimation.

The pretrained motion encoder extracts patch-level representations $\mathbf H_j=\mathcal F_1(\mathbf W_j)$, which are transformed into interval-specific motion features through the Transformer decoder $\mathcal D$.
The decoder aggregates temporal information across the input window and adopts the same pairwise parameter-sharing strategy as the encoder.
The unified regression head maps the decoded motion features to velocity and uncertainty estimates as:
\begin{equation}
    \begin{aligned}
        \hat{\mathbf v}_{i,j}^{b}
        &=\operatorname{MLP}_v([\mathcal D(\mathbf H_j)]_i),\\
        \boldsymbol\ell_{i,j}
        &=\operatorname{MLP}_u([\mathcal D(\mathbf H_j)]_i).
    \end{aligned}
    \label{eq:unified_velocity_head}
\end{equation}
where $[\mathcal D(\mathbf H_j)]_i$ denotes the decoded motion feature corresponding to interval $i$ within window $\mathbf W_j$.
$\operatorname{MLP}_v$ and $\operatorname{MLP}_u$ denote two independent regression branches predicting the mean body-frame velocity $\hat{\mathbf v}_{i,j}^{b}$ and per-axis log standard deviations $\boldsymbol\ell_{i,j}$, respectively.

The velocity regression loss is formulated as:
\begin{equation}
    L_{\mathrm{vel}}
    =
    \frac{1}{k}
    \sum_{i\in\mathcal I_j}
    \left\|\hat{\mathbf v}_{i,j}^{b}-\mathbf v_i^b\right\|_2,
    \label{eq:velocity_regression}
\end{equation}
where $\mathbf v_i^b$ denotes the reference mean body-frame velocity of interval $i$.
This objective avoids the quadratic amplification of large residuals associated with squared-error regression.

We characterize each velocity prediction using a Gaussian distribution with mean $\hat{\mathbf v}_{i,j}^{b}$ and diagonal covariance:
\begin{equation}
    \hat{\boldsymbol\Sigma}_{i,j}
    =
    \operatorname{diag}\left(
        [\exp(\boldsymbol\ell_{i,j})]^2
    \right),
    \label{eq:velocity_covariance}
\end{equation}
where the exponential and square operations are applied element-wise. 

To reduce sensitivity to large prediction errors, we employ the continuous ranked probability score (CRPS)~\cite{gneiting2007strictly} for probabilistic velocity regression.
For a Gaussian prediction with residual $e$ and standard deviation $\sigma$, CRPS is expressed as:
\begin{equation}
    S(e,\sigma)
    =
    e(2\Phi(z)-1)
    +2\sigma\phi(z)
    -\frac{\sigma}{\sqrt{\pi}},
    \label{eq:gaussian_crps}
\end{equation}
where $z=e/\sigma$, and $\phi$ and $\Phi$ denote the standard normal density and cumulative distribution functions.
Compared with Gaussian negative log-likelihood, CRPS provides a bounded residual gradient, $|\partial S/\partial e|\leq 1$, reducing the influence of large prediction errors during cross-platform training.
We thus formulate the distributional loss by averaging the CRPS over all velocity components and motion intervals within each window:
\begin{equation}
    L_{\mathrm{crps}}
    =
    \frac{1}{k}
    \sum_{i\in\mathcal I_j}
    \operatorname{mean}\left[
        S\left(
            \hat{\mathbf v}_{i,j}^{b}-\mathbf v_i^b,
            \exp(\boldsymbol\ell_{i,j})
        \right)
    \right],
    \label{eq:velocity_crps}
\end{equation}
where $S$ is applied element-wise to the velocity residuals and predicted standard deviations.

The pretrained encoder and unified regression head are jointly fine-tuned on labeled IMU sequences across heterogeneous platforms by minimizing:
\begin{equation}
    L_{\mathrm{ft}}
    =
    \lambda_v L_{\mathrm{vel}}
    +
    \lambda_c L_{\mathrm{crps}},
    \label{eq:finetuning_loss}
\end{equation}
where $\lambda_v$ and $\lambda_c$ balance velocity accuracy and distributional supervision.

\subsection{Covariance-Intersection-Based Historical Filtering}
\label{sec:history_fusion}

Consecutive sliding windows provide multiple velocity estimates for the same motion interval under different temporal contexts. However, their prediction errors may be correlated due to overlapping IMU measurements. To exploit these complementary estimates without assuming error independence, we introduce a covariance-intersection (CI)-based historical filtering mechanism.

For each motion interval $i$, the filter maintains a historical velocity estimate $\tilde{\mathbf v}_{i,j}^{b}$ and its covariance $\tilde{\boldsymbol\Sigma}_{i,j}$.
The historical state is initialized from the first network prediction and recursively updated as subsequent predictions become available.
At each update, the previous fused estimate serves as the prior, while the current network prediction provides a new observation:
$\hat{\mathbf v}_{i,j}^{b}=\mathbf v_i^b+\boldsymbol\epsilon_{i,j}$,
where $\boldsymbol\epsilon_{i,j}$ denotes the prediction error characterized by the estimated covariance $\hat{\boldsymbol\Sigma}_{i,j}$.
To account for variations in prediction reliability across overlapping windows, we adaptively fuse these estimates according to their associated uncertainties.

Let $\mathbf P=\tilde{\boldsymbol\Sigma}_{i,j-1}$ and $\mathbf R=\hat{\boldsymbol\Sigma}_{i,j}$ denote the historical and predicted covariances.
Assuming that they bound the corresponding error second moments, covariance intersection provides the following error bound:
\begin{equation}
    \operatorname{tr}(\mathbf P_e)
    \leq
    \operatorname{tr}\left(
        \frac{(\mathbf I-\mathbf G)\mathbf P
        (\mathbf I-\mathbf G)^\top}{\alpha}
        +
        \frac{\mathbf G\mathbf R\mathbf G^\top}{1-\alpha}
    \right),
    \label{eq:conservative_covariance}
\end{equation}
where $\mathbf P_e$ denotes the fused error second-moment matrix, $\mathbf G$ is the fusion gain, and $\alpha\in(0,1)$ is the intersection weight.
We minimize this bound to obtain the recursive update:
\begin{equation}
    \begin{aligned}
        \tilde{\boldsymbol\Sigma}_{i,j}
        &=
        \left(
            \alpha\mathbf P^{-1}
            +(1-\alpha)\mathbf R^{-1}
        \right)^{-1},\\
        \mathbf G_{i,j}
        &=
        (1-\alpha)\tilde{\boldsymbol\Sigma}_{i,j}\mathbf R^{-1},\\
        \tilde{\mathbf v}_{i,j}^{b}
        &=
        \tilde{\mathbf v}_{i,j-1}^{b}
        +\mathbf G_{i,j}
        \left(
            \hat{\mathbf v}_{i,j}^{b}
            -\tilde{\mathbf v}_{i,j-1}^{b}
        \right).
    \end{aligned}
    \label{eq:historical_fusion}
\end{equation}
where $i\in\mathcal I_j\cap\mathcal I_{j-1}$.

The resulting velocity estimates are refined according to their predictive uncertainties, mitigating overconfidence induced by correlated predictions.

\begin{figure*}[t]
    \centering
    \includegraphics[width=0.9\textwidth]{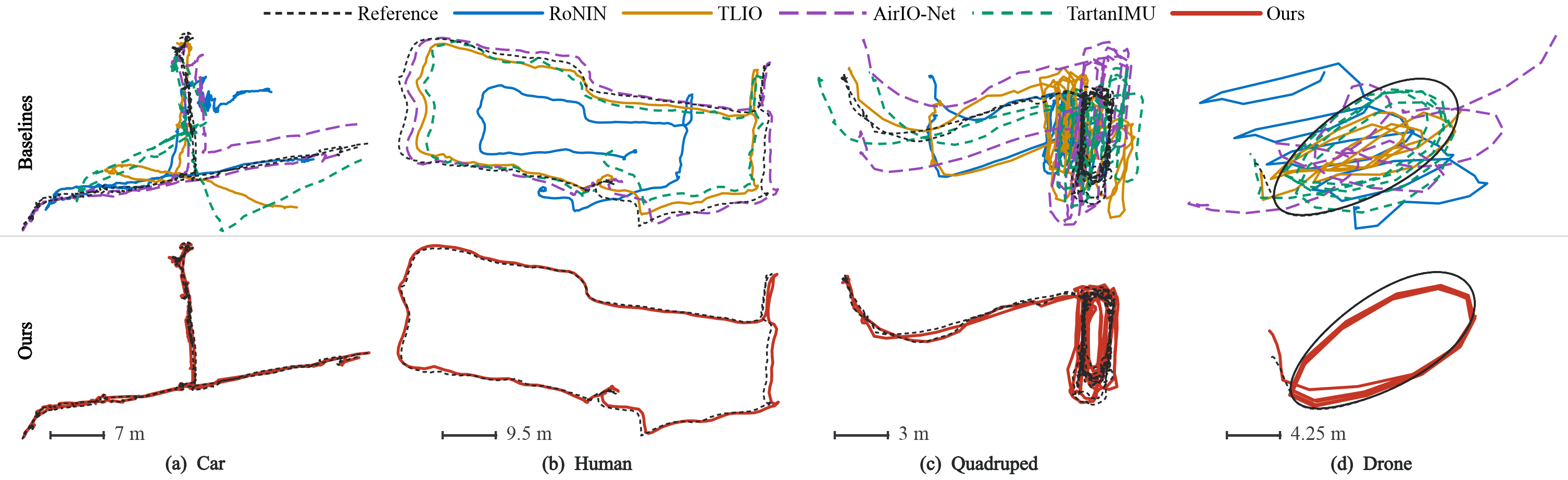}

    \vspace{-12pt}
    \caption{Qualitative trajectory comparison across heterogeneous motion platforms. Compared with the baselines, UniIO (red) produces trajectories that more closely follow the references (black dashed lines), better preserving path scale and geometric structure across diverse motion patterns.}
    \label{fig:trajectory_comparison}
    \vspace{-10pt}
\end{figure*}

\section{Experiments}

\subsection{Experimental Setup}

\subsubsection{Datasets and Baselines}
We evaluate UniIO on five public datasets covering diverse motion platforms: TLIO~\cite{liu2020tlio} for pedestrian navigation, MIPO~\cite{yang2023multi} and GrandTour~\cite{tuna2026grandtour} for quadrupedal locomotion, Humanoid~\cite{qiu2026ssio} for bipedal locomotion, and TartanIMU~\cite{imuchallenge2026} for multi-platform motion estimation.
For TartanIMU, we use the public validation split due to the unavailability of test ground truth.
We compare UniIO with representative platform-specific methods, including AI-IMU~\cite{brossard2020ai} for ground vehicles, RoNIN~\cite{herath2020ronin} and TLIO~\cite{liu2020tlio} for pedestrians, and AirIO~\cite{qiu2025airio} for UAVs, as well as TartanIMU~\cite{zhao2025tartanimu} and X-IONet\cite{shen2026xionet}, which employs platform-specific regression heads for cross-platform motion estimation.

\subsubsection{Metrics}
We evaluate estimation accuracy using absolute velocity error (AVE, m/s) and absolute trajectory error (ATE, m).
AVE measures the mean Euclidean velocity error, while ATE measures the positional RMSE after rigid trajectory alignment.
For fair comparison, all body-frame velocity prediction methods use the same reference orientations for trajectory reconstruction during ATE evaluation.

\subsubsection{Training Details}
Both training stages use NVIDIA RTX 4090 GPUs and AdamW with a weight decay of 0.05.
The encoder and decoder comprise eight and six Transformer layers with pairwise parameter sharing.
UniIO is pretrained on unlabeled IMU sequences and jointly fine-tuned on labeled data from the training splits of all five datasets.
Newly initialized modules use an initial learning rate of $3\times10^{-4}$.
Inference uses 10-second windows with a stride of 1~s.
Baselines use official weights when available or are retrained following their original protocols.

\subsection{Inertial Odometry Performance Evaluation}
We evaluate the velocity and trajectory estimation accuracy of UniIO against representative IO baselines across multiple public datasets.
As shown in Table~\ref{tab:accuracy_comparison}, UniIO consistently achieves the lowest AVE and ATE across all evaluated datasets and motion platforms.
Compared with the best-performing baselines, UniIO achieves substantial accuracy improvements, particularly on the MIPO and TartanIMU datasets.
On the TartanIMU vehicle and drone subsets, UniIO reduces ATE by 53.1\% and 52.0\%, respectively.

Fig.~\ref{fig:trajectory_comparison} further presents qualitative comparisons across distinct motion patterns.
While existing methods exhibit scale distortion and accumulated drift, UniIO closely follows the reference trajectories and better preserves the geometric structure of repeated traversals on quadruped and drone platforms.
These results demonstrate the effectiveness of a single unified model for accurate cross-platform motion estimation.

\begin{figure}[t]
    \centering
    \includegraphics[width=0.5\textwidth]{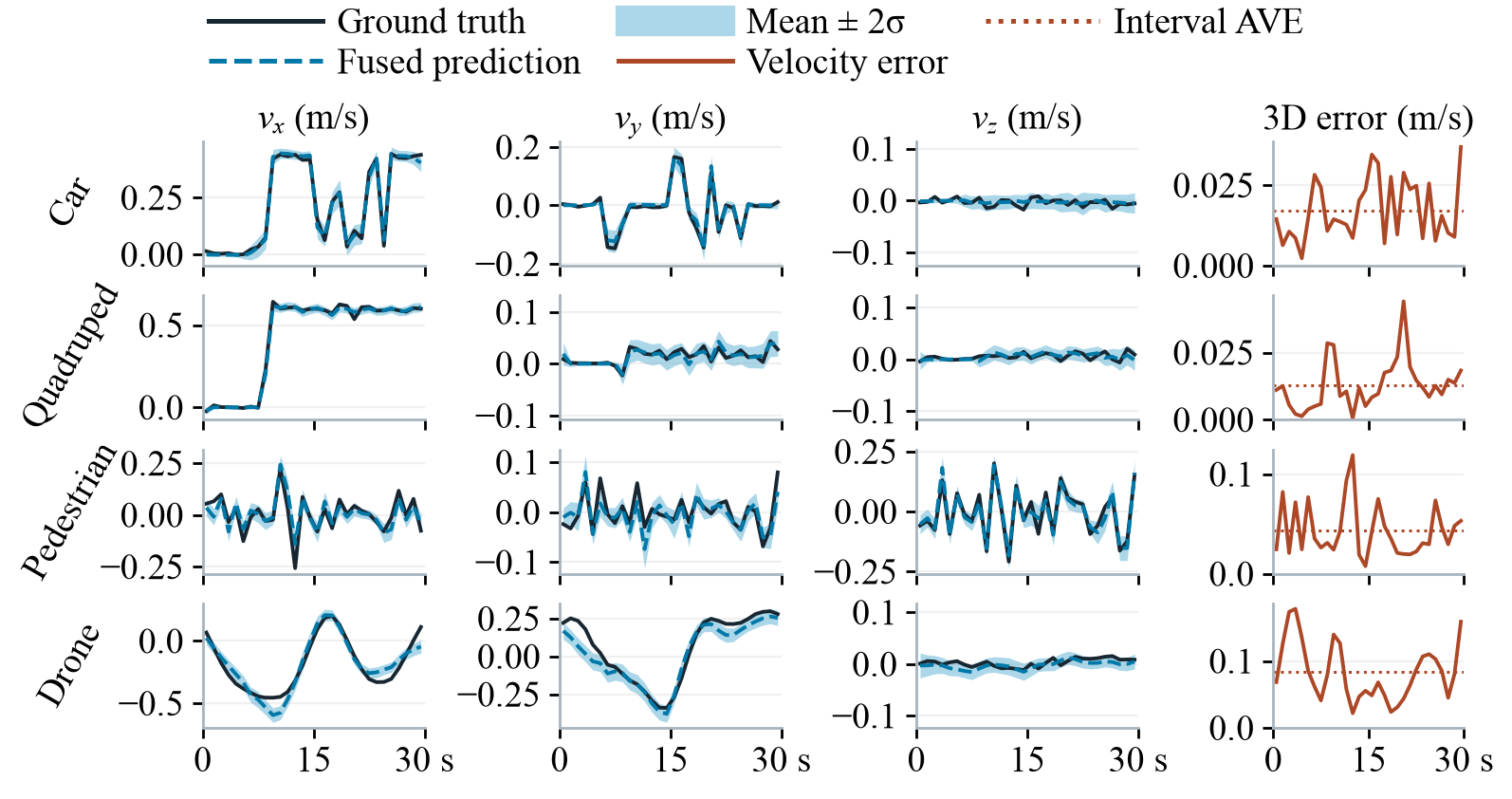}
    \vspace{-15pt}
    \caption{Cross-platform velocity estimation and uncertainty analysis across vehicles, quadrupeds, pedestrians, and UAVs.
The first three columns compare predicted and ground-truth body-frame velocities, with shaded regions representing $\pm 2\sigma$ uncertainty bounds.
The last column shows the 3D velocity error and its temporal mean.}
    \label{fig:cross-plateform}
    \vspace{-15pt}
\end{figure}

\subsection{Cross-Platform Adaptability}

To investigate the adaptability of UniIO to distinct motion dynamics, we analyze interval-wise body-frame velocity predictions across car, quadruped, pedestrian, and drone using the same trained model. As shown in Fig.~\ref{fig:cross-plateform}, car and quadruped motions are dominated by forward velocity, whereas pedestrian and drone motions exhibit more complex multi-axis variations.
UniIO effectively captures repeated vehicle acceleration and deceleration, quadruped motion transitions, rapid pedestrian velocity fluctuations, and continuous drone velocity reversals.
Furthermore, the predicted uncertainties characterize variations in estimation confidence across different motion conditions.
These results illustrate the ability of a unified model to accommodate distinct motion patterns without platform-specific components.

\section{Conclusion} 
\label{sec:conclusion}

This work proposes UniIO, a unified framework for cross-platform inertial odometry. UniIO learns transferable motion representations through self-supervised masked reconstruction and enables velocity estimation across heterogeneous platforms using a shared probabilistic regression head. A covariance-intersection-based historical fusion mechanism further refines velocity estimates from overlapping windows while accounting for correlated prediction errors. Experiments on five public datasets demonstrate state-of-the-art performance over the strongest dataset-specific baselines.

\newpage
\bibliographystyle{plainnat}
\bibliography{references}

\end{document}